\documentclass{article}

\usepackage{graphicx}
\usepackage{multirow}
\usepackage{subcaption}
\usepackage{algorithm}
\usepackage{algpseudocode}
\usepackage{xcolor}
\usepackage{amsmath,amssymb}
\usepackage[preprint]{neurips_2026}

\usepackage[utf8]{inputenc} 
\usepackage[T1]{fontenc}    
\usepackage{hyperref}       
\usepackage{url}            
\usepackage{booktabs}       
\usepackage{amsfonts}       
\usepackage{nicefrac}       
\usepackage{microtype}      
\usepackage{xcolor}         

\title{Making Generative Protein Language Models Faster and Less Repetitive with Post-Training}

\author{%
  Jake Silberg \\
  Stanford University\\
\\
   \And
   Anshul Kundaje \\
   Stanford University \\
   \AND
   James Zou \\
   Stanford University \\
}

\begin{document}

\maketitle

\begin{abstract}
  Generative protein language models such as DPLM can exhibit degenerate collapse during generation, producing full sequences of repeats. Inspired by lessons from natural language, we show that post-training with self-correction and RL techniques yields a model that can generate quality, foldable proteins 25x faster than DPLM without mode collapse. We show the same pipeline also improves sequence-only generation in ESM3. We then demonstrate that the self-correction fine-tuning reduces repetition to better match the distribution of natural proteins by surgically changing the predicted distribution at already unmasked positions, with little change to the predictions at masked positions. Finally, we show that this self-corrected checkpoint outperforms the original DPLM checkpoint when used within DISCO, a recently released unified structure and sequence generative model. This drop-in change can reduce overgeneration of the most problematic amino acids by 7\%. Code at \href{https://github.com/jsilbergDS/PostProt}{https://github.com/jsilbergDS/PostProt}
\end{abstract}

\section{Introduction}

\begin{figure}[h!]
    \centering
    \includegraphics[width=.85\textwidth]{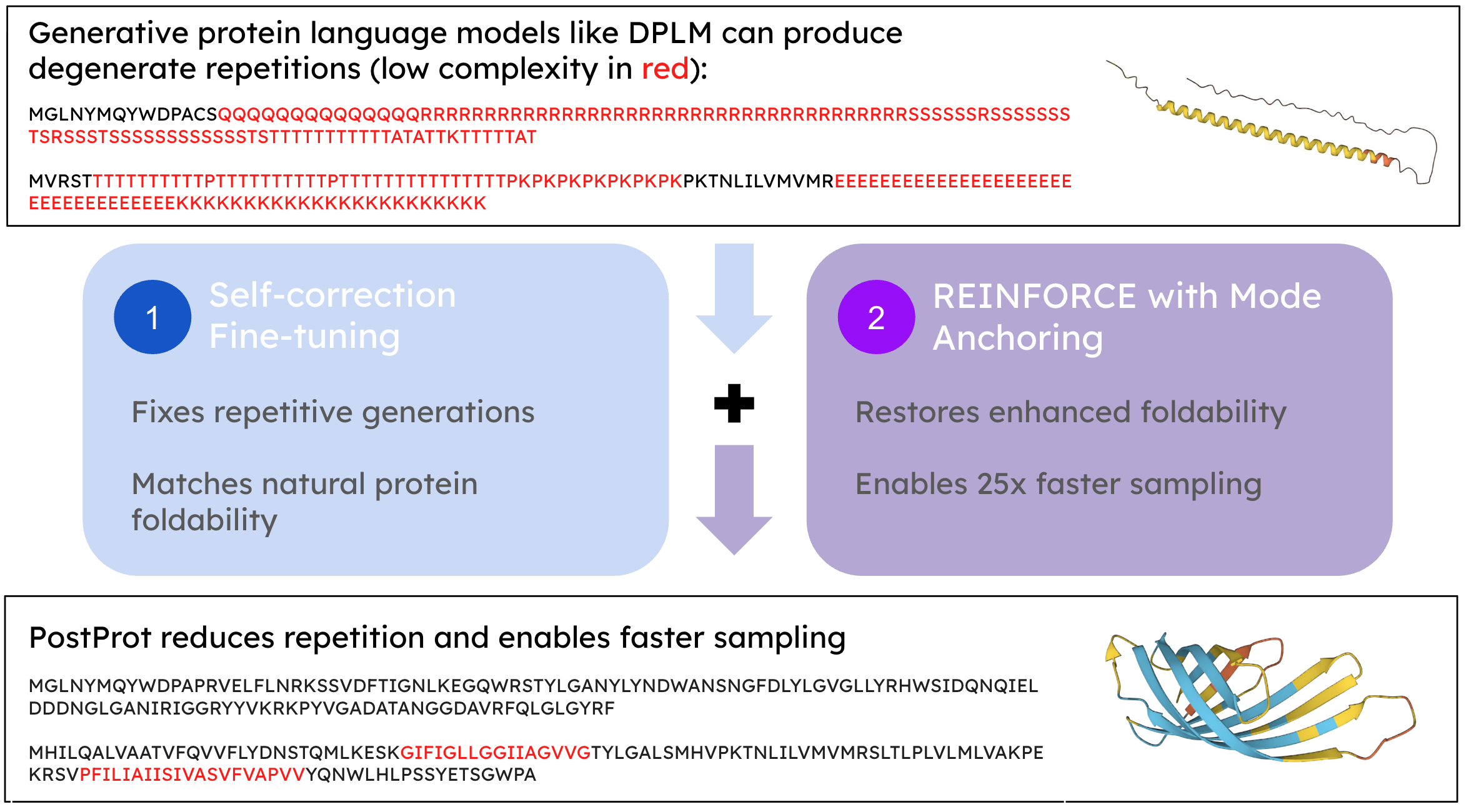}
    \caption{Our post-training pipeline, with example in-filling generations from DPLM and PostProt, matched by prompt. This shows the reduction in low complexity regions in \textcolor{red}{red} vs. DPLM baseline.}
    \label{fig:overview}
\end{figure}

Deep Learning has revolutionized the analysis of proteins, from models that predict proteins' structure from their sequences like AlphaFold 3 (\cite{abramson2024accurate}), to models that predict protein sequences given a starting structure, like ProteinMPNN (\cite{dauparas2022robust}). Generative protein models like RFdiffusion (\cite{watson2023novo}) can generate new structures that act as novel enzymes or binders to target proteins. Where the target structure may be flexible or unknown, sequence-only generative protein language models can still generate promising binders, with particular progress on therapeutic peptides (\cite{chen2025areuredi,tang2025peptune}). Longer monomers can be generated with protein language models trained on a large corpus of natural sequences using autoregressive approaches like ProGen3 (\cite{bhatnagar2025scaling}), or discrete diffusion models like DPLM (\cite{wang2024diffusion}). Recently, progress has been made in merging these structure and sequence approaches, with models like BoltzGen (\cite{stark2025boltzgen}) that operate on structures, hiding or unhiding atoms of amino acids to determine their identity, and DISCO (\cite{rector2026general}) which uses a combination of continuous diffusion for the structure, and discrete diffusion for the sequence to generate a self-consistent pair. Importantly, DISCO utilizes DPLM to replace the Multiple Sequence Alignment module from AlphaFold 3. 

While all the models mentioned above have impressive results, there are some specific challenges that continue to be uncovered. In particular, sequence-only generative protein language models can produce highly repetitive sequences. While this problem was first mentioned in UCCS (\cite{zhang2026controlling}), we conduct a more thorough analysis of this behavior in DPLM, finding that 10.8\% of generations are composed of more than half low complexity repeats. With DISCO, the authors show that the model, like ProteinMPNN, generates Glutamic Acid (E) and Lysine (K) much more frequently than they appear in the Protein Data Bank. This could pose an issue for future uses of the model, given that other recent work has found high levels of E and K in AI-generated proteins to be associated with problems in wet lab experiments (\cite{didi2026scaling} \cite{kosonocky2026validation}).  

In this work, we demonstrate that post-training DPLM can help with the above issues. In particular, we make the following contributions: 
\begin{itemize}
    \item We introduce a two-stage pipeline, PostProt, based on self-correction fine-tuning and RL post-training techniques from natural language (\cite{schiff2026learn}, \cite{gx2025kl}). We show that PostProt produces less repetitive sequences that match the structural performance of DPLM, but generated in 25x fewer timesteps (20 vs 500). We show this pipeline also improves ESM3.
    \item We show that self-correction fine-tuning is the key to reducing repetitive generations by altering the categorical distributions at the unmasked positions while leaving the masked positions relatively unchanged, as well as lowering the magnitude of the logits. This allows repetitive regions to be remasked more than in DPLM. We term our intermediate checkpoint with only self-correction fine-tuning as PostProt-n.  
    \item Finally, we show that a one-line change in DISCO, using our PostProt-n checkpoint instead of the original DPLM checkpoint, reduces the overgeneration of problematic amino acids in both the unconditional and conditional settings by up to 7\%. 
\end{itemize}

We note that while there are several works applying RL methods to improve protein language models, they often focus on autoregressive models (\cite{stocco2024guiding}) and inverse folding  tasks (\cite{wang2024fine}). However, most relevant to our work methodologically is DDPP (\cite{rector2024steering}), which also post-trains DPLM on a reward that includes ESMFold (\cite{lin2023evolutionary}) confidence metrics, but focuses on miniaturizing proteins and improving performance on beta sheets, rather than reducing repetition and evaluation iterations. DDPP's fine-tuned DPLM still uses 500 iterations at generation time. Concurrent work on DPLM-evo \cite{wang2026towards}, which adds, deletes, and mutates amino acids, briefly notes without explanation that this model produces fewer repetitive generations than DPLM, with minimal analysis. Most relevant to our work application-wise is UCCS (\cite{zhang2026controlling}) which introduced several metrics that we optimize. However, we focus on understanding and correcting the model itself rather than post-hoc steering during inference. 

\section{Methods details}\label{sec:Methods}

\newcommand{\Loss}{\mathcal{L}}
\newcommand{\sg}{\mathrm{sg}}
\newcommand{\onehot}{\mathrm{one\_hot}}

\begin{algorithm}
\caption{Self-Correction Fine-tuning from ProSeCo}
\label{alg:proseco}
\begin{algorithmic}[1]
\State \textbf{Given:} training data $\mathcal{D}$, model $\mathbf{x}_\theta$ with parameters $\theta$, corruption process $q$, noise schedule $\alpha_t$.
\Repeat
    \State Sample $\mathbf{x}^{1:L} \sim \mathcal{D}$, \, $t \sim \mathcal{U}[0,1]$; \, compute $\alpha_t, \dot{\alpha}_t$.
    \State Sample $\mathbf{z}_t^{1:L} \sim q(\mathbf{z}_t^{1:L} \mid \mathbf{x})$
    \State Compute $\mathbf{x}_\theta(\mathbf{z}_t^{1:L})$
    \State $\Loss^{\mathcal{MDM}}(\theta) \leftarrow \dfrac{\dot{\alpha}_t}{1-\alpha_t} \sum_{\ell=1}^{L} \delta_{\mathbf{z}_t^\ell, \mathbf{m}} \log \langle \mathbf{x}_\theta^\ell(\mathbf{z}_t^{1:L}), \mathbf{x}^\ell \rangle$ \quad \textcolor{purple}{// Masked Diffusion loss}
    \State $\mathbf{y}_t^\ell \leftarrow \sg(\onehot(\arg\max_i \mathbf{x}_\theta^\ell(\mathbf{z}_t)_i))$ for $\ell \in [1,L]$ \quad \textcolor{purple}{// Sample (or argmax) from model}
    \State Compute $\mathbf{x}_\theta(\mathbf{y}_t^{1:L})$ \quad \textcolor{purple}{// Second forward pass with full context}
    \State $\Loss^{\mathcal{SC}}(\theta) \leftarrow \dfrac{\dot{\alpha}_t}{1-\alpha_t} \sum_{\ell=1}^{L} \log \langle \mathbf{x}_\theta^\ell(\mathbf{y}_t^{1:L}), \mathbf{x}^\ell \rangle$
    \State Gradient descent step on $\Loss^{\mathcal{MDM}}(\theta) + \Loss^{\mathcal{SC}}(\theta)$.
\Until{converged}
\end{algorithmic}
\end{algorithm}

Our post-training pipeline consists of two stages. First, we apply self-correction fine-tuning (ProSeCo, \cite{schiff2026learn}) to DPLM, with supervised training on 500K sequences from the UniRef50 train split. ProSeCo uses two forward passes. The first is for calculating the masked diffusion loss and obtaining the predicted categorical distribution. We sample from this distribution (or, as in the original paper, use the argmax). Then, there is a second forward pass using the one-hot representation of the sampled sequence with full context, to calculate the cross-entropy loss with the ground truth sequence. For convenience, the annotated ProSeCo training procedure is in Algorithm \ref{alg:proseco}. We do not utilize the ProSeCo inference procedure, given that DPLM already incorporates remasking in its procedure. 

\begin{algorithm}
\caption{Discrete Diffusion-Adapted Mode Anchored Reward Augmentation}
\label{alg:mara_dd}
\begin{algorithmic}[1]
\State \textbf{Given:} current policy $\pi_\theta$, reference $\pi_{\text{ref}}$, reward function $R$, regularization coefficient $\beta$, threshold for good answers $\tau \in \mathbb{R}$, $\tau \leq \max_y R(y)$, diffusion steps $T$, batch size $B$, sequence length $L$.

\Statex \textcolor{purple}{\textbf{Step 1: Diffusion rollout}}
\For{$i = 1, \ldots, B$}
    \State Initialize $x^{(i)}_T$ fully masked; \, $t^{f}_{i,\ell} \gets \varnothing$ finalization time step for all positions $\ell$.
    \For{$t = T-1, \ldots, 0$ }
        \State Compute and cache $\log\pi_\theta(\cdot \mid x^{(i)}_{t+1})$ \quad \textcolor{purple}{// LoRA \emph{on}, log-probs for REINFORCE}
        \State Compute and cache $\log \pi_{\text{ref}}(\cdot \mid x^{(i)}_{t+1})$ \quad \textcolor{purple}{// LoRA \emph{off}}
        \State Sample $x^{(i)}_t \sim \pi_\theta(\cdot \mid x^{(i)}_{t+1})$, apply the remasking procedure.
        \For{each position $\ell$}
            \State If $t^{f}_{i,\ell}$ is $\varnothing$ and $\ell$ was \emph{not} remasked at step $t$: \, $t^{f}_{i,\ell} \gets t$.

            \State If $\ell$ remasked at step $t$: \, $t^{f}_{i,\ell} \gets \varnothing$.
        \EndFor
    \EndFor
    \State Set $y_i \gets x^{(i)}_0$ \quad
\EndFor

\Statex \textcolor{purple}{\textbf{Step 2: Index cached reference log-probs to compute $\bar{\pi}_{\text{ref}}$.}}
\For{each $y_i$ in batch}
    \State $\displaystyle \bar{\pi}_{\text{ref}}(y_i) \;\gets\; \frac{1}{L} \sum_{\ell=1}^{L} \log \pi_{\text{ref}}\!\bigl(y_i^{\ell} \,\big|\, x^{(i)}_{t^{f}_{i,\ell} + 1}\bigr)$ \quad \textcolor{purple}{// cached already}
\EndFor

\Statex \textcolor{purple}{\textbf{Step 3: MARA reward augmentation.}}
\State Pick anchor trajectory: $z = \arg\max_{i} \bar{\pi}_{\text{ref}}(y_i)$, \,s.t. $R(y_i) \geq \tau$.
\For{each $y_i$ in batch}
    \State $\displaystyle \bar{r}_i \;=\; \begin{cases} R(z) + \beta\bigl(\bar{\pi}_{\text{ref}}(z) - \bar{\pi}_{\text{ref}}(y_i)\bigr) & \text{if } R(y_i) \geq \tau \\ R(y_i) & \text{otherwise} \end{cases}$
\EndFor
\State Optimize policy parameters $\theta$ using augmented rewards $\{\bar{r}_i\}_{i=1}^{N}$ and log-probs cache.
\end{algorithmic}
\end{algorithm}

Second, we use REINFORCE post-training (\cite{williams1992simple}). Our procedure folds each batch of generations with ESMfold during the RL training loop to calculate a Utility score, the average of pTM and pLDDT, which forms the reward. We find that as few as 100-120 RL training steps can push the model to generate from high utility portions of the protein space without collapse. To avoid mode collapse, we adapt the training objective in MARA for discrete diffusion as a novel contribution. Specifically, whenever we need to calculate the log probability of a generation, we use pseudo log probability of each token $i$, calculated at the step (and with the context) at which that token was finalized. Thus, the pseudo log probability for each token is calculated from the last step at which it was unmasked and remains unmasked, regardless of how many times it was remasked or resampled during the rollout. We describe this in Algorithm \ref{alg:mara_dd}. We set $\tau$ at the 75th percentile of generations and use $\beta=0.05$.

Thus, the logits for position $i$ at any earlier or later time steps do not affect the gradient updates. This ensures that only the actual prediction, at the time it entered the context for the final generation, affects the gradient, but differs from some other remasking discrete diffusion RL approaches (\cite{he2025mdpo}).

\section{Results: PostProt generates foldable proteins 25x faster with fewer repetitive generations}

\begin{figure}[h!]
    \centering
    \includegraphics[width=.9\textwidth]{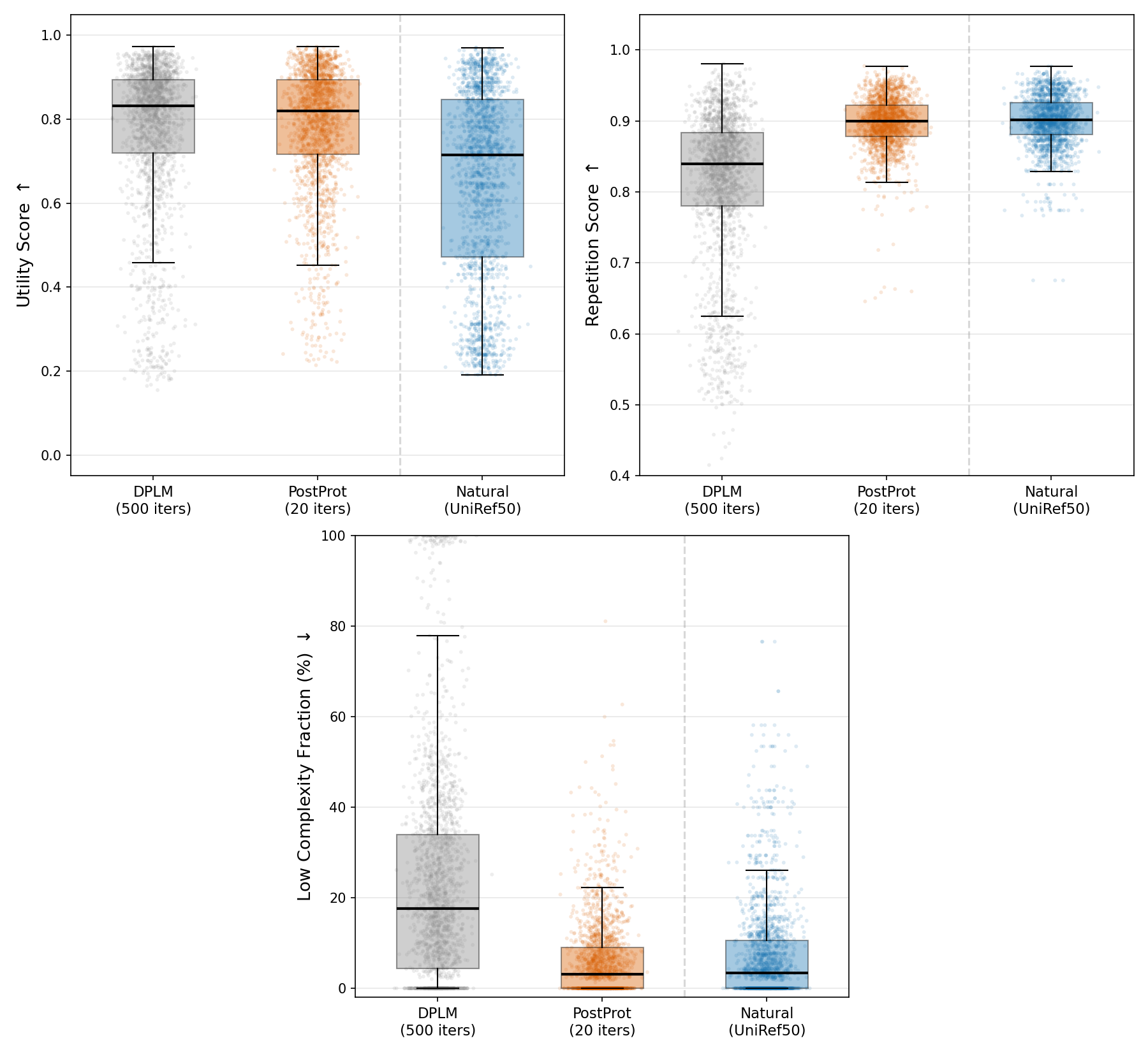}
    \caption{PostProt matches DPLM on utility with 25x fewer timesteps, while significantly reducing degenerate repetition in generation}
    \label{fig:your-label}
\end{figure}

One challenge in sequence-only generative protein modeling is determining the distribution we want the trained model to sample from. On this question, there are generally two views. The first is that, like in any machine learning problem, our final generative model should sample from its training distribution, that is, the corpus of natural proteins from a database like UniRef50. We return to this view in the next section. 

The second view is that, because these models will be used to design \textit{de novo} proteins, we want to bias their generations towards a better distribution, such as the distribution of proteins whose structures we can reliably predict with models like AlphaFold, ESMFold, or others. In this view, we want to optimize metrics usually referred to as ``designability" or ``foldability" or ``utility" that are usually based on confidence metrics from structural prediction models such as pLDDT, PAE, and pTM. Works like DPLM, as well as more recent work on improving discrete diffusion sampling with planning (\cite{peng2025path}, \cite{peng2025planner}) focus on these metrics while highlighting the need to maintain generation diversity. 

Here, we focus on this designability goal, of training a sequence-only generative protein language model that matches the foldability of DPLM, but with fewer memorized or repetitive generations, and in fewer time steps. After training, we score PostProt's generations with the following metrics: For reducing degenerate repetition, we use the repetition score R(x) from UCCS (\cite{zhang2026controlling}) that measures single, double, and triplet amino acid repeats. We also measure the Low Complexity Fraction, the percentage of the sequence flagged by the bioinformatics tool segmasker as low complexity under default settings (\cite{camacho2009blast+}). For foldability, we use the Utility Score from UCCS, the average of pTM and pLDDT. The results for unconditional generation are shown in Figure \ref{fig:your-label}. 

We note several key findings. First, PostProt produces only 0.4\% of sequences with >50\% low complexity fraction, compared to 10.8\% for DPLM, a 96\% reduction. This much more closely matches the nearly negligible low complexity fractions of natural proteins. Second, while our model uses 25x fewer timesteps than the baseline DPLM model, we generate proteins with a nearly identical distribution of utility scores (and the mean utility of PostProt is slightly higher). 

As sense checks that PostProt is not collapsing in sequence or structure space, we report in Table \ref{tab:uniqueness_clusters} the number of quality generation clusters in both sequence and structure space. To calculate this, we generate 2000 proteins with DPLM, and 2000 with PostProt. We remove generations that significantly exceed natural proteins in Low Complexity Fraction (>.3). For sequence uniqueness, we cluster with MMseqs2 (\cite{steinegger2017mmseqs2}) at 30\% identity and coverage of 80\%. For structural uniqueness, we structurally align with TM-align (\cite{zhang2005tm} and cluster the generations at TMscore>.5. The number of clusters thus acts a proxy for the usefulness of each model at generating diverse but natural proteins. 

Finally to ensure that we are not overfitting to ESMFold, we can also fold our generations using another model, in this case ESM3 (the same folding used in UCCS). The mean utility scores improved  from .834 with base DPLM to .848, again in 25x fewer decoding timesteps.

\begin{table}[h]
\centering
\caption{Unique cluster counts from 2000 generations after low-complexity filtering ($\text{LC} > 0.3$ sequences removed).
\textit{Quality sequences:} number of clusters from MMseqs2 clustering at $\geq 30\%$ sequence identity.
\textit{Quality structures:} number of clusters from greedy structural clustering at $\text{TM} \geq 0.5$.}
\label{tab:uniqueness_clusters}
\begin{tabular}{lcc}
\toprule
 & DPLM (500 iters) & PostProt (20 iters) \\
\midrule
Quality sequence clusters  & 834 & \textbf{1267} \\
Quality structure clusters &  338 &  \textbf{397} \\
\bottomrule
\end{tabular}
\end{table}

\subsection{Our two stage pipeline similarly improves ESM3 sequence-only generation}

ESM3 (\cite{hayes2025simulating}) can also be thought of as a discrete diffusion model like DPLM in that it starts from a fully masked sequence and progressively unmasks it. As a result, we can apply our pipeline to sequence-only generation with ESM3. We run 250,000 sequences (15,625 steps) of self-correction fine-tuning, followed by 30 steps of MARA RL, with results in Table \ref{tab:esm3_main}. We train at the settings from the ESM3 paper, with constant temperature of 0.7 and entropy-based decoding, though the results appear to generalize to random decoding as well. 

\begin{table}[h]
\centering
\caption{ESM3 mean performance over 300 generations with two decoding protocols. We compare to the ESM3 paper, which uses entropy decoding and a constant temperature of 0.7. To enable comparison to UCCS, we also test decoding with random decoding order and temperature annealing.}
\label{tab:esm3_main}
\begin{tabular}{lccccc}
\toprule
Model & Steps & $R(x)\uparrow$ & $U$ ESM3 $\uparrow$ & $U$ ESMFold $\uparrow$ & LC (\%)$\downarrow$ \\
\midrule
\multicolumn{6}{l}{\textbf{Decoding settings from ESM3 paper }} \\
base ESM3 & $L$ (293 avg) & 0.736 & 0.626 & 0.496 & 47.67 \\
\textbf{ours} & 20 & \textbf{0.816} & \textbf{0.800} & \textbf{0.754} & \textbf{29.00} \\
\midrule[\heavyrulewidth]
\multicolumn{6}{l}{\textbf{Decoding settings from UCCS paper}} \\
base ESM3 & 20 & 0.425 & 0.574 & 0.469 & 93.55 \\
UCCS (Zhang et al.) & 20 & 0.631 & 0.646 & --- & --- \\
\textbf{ours} & 20 & \textbf{0.741} & \textbf{0.843} & \textbf{0.790} & \textbf{48.24} \\
\bottomrule
\end{tabular}
\end{table}

\subsection{Faster generation enables inference-time scaling for conditional generation}

We also report conditional generation in Table \ref{tab:cond_means}. We start from the in-filling task from UCCS. However, we add two additional tasks, in-filling outwards by unmasking the middle 10\% of amino acids of a random real protein from the UniRef50 validation set, and in-filling by unmasking 10\% of amino acids at random throughout the sequence. We randomly sampled 200 proteins from the UniRef50 validation set for these tasks, resulting in 600 "prompts" for conditional generation. Because of the speed of PostProt generation, we can scale up generation while matching the wall clock time of DPLM. Specifically, for each prompt, we generate 2 proteins with PostProt, fold with ESMfold, and keep the best Utility score. For 600 prompts, including folding time with ESMFold, this runs in 35 minutes on one H100. For the DPLM base model, one generation per prompt, with folding, runs in 42 minutes on one H100. Thus, we can see inference-time scaling allows PostProt to outperform DPLM with a fixed wall-clock budget on conditional generation. On each task, PostProt significantly beats DPLM on repetition score and low complexity content, with higher mean utility scores thanks to the best-of-2 approach filtering out the lowest utility generations.

\begin{table}[h]
\centering
\caption{Mean conditional generation metrics on 200 natural-protein prompts per task (best-of-2 for PostProt, single sample for DPLM).}
\label{tab:cond_means}
\begin{tabular}{ll ccc}
\toprule
Model & Mask & $U(x)\uparrow$ & $R(x)\uparrow$ & LC (\%)$\downarrow$ \\
\midrule
\multirow{3}{*}{DPLM}    & prefix-10  & 0.675 & 0.792 & 25.2 \\
                         & random-10  & 0.718 & 0.839 & 22.4 \\
                         & middle-10  & 0.650 & 0.799 & 30.5 \\
\midrule
\multirow{3}{*}{PostProt} & prefix-10  & \textbf{0.729} & \textbf{0.903} & \textbf{8.8}  \\
                         & random-10  & \textbf{0.752} & \textbf{0.911} & \textbf{5.4}  \\
                         & middle-10  & \textbf{0.712} & \textbf{0.907} & \textbf{8.6}  \\
\bottomrule
\end{tabular}
\end{table}

\section{Understanding PostProt: How self-correction reduces degenerate sequences}

Having shown that we can intentionally bias our model toward high-confidence structures through a combination of self-correction fine-tuning and RL post-training, we now show that self-correction was the key to a base model that best samples from the natural distribution of proteins without degenerate repetition. These results highlight a key challenge in discrete diffusion models, that even though the training objective is unbiased in theory, vanilla sampling often results in suboptimal behaviors. Many strategies have been explored to improve performance, including choosing which tokens to sample based on greedy metrics or a Planner Model (\cite{peng2025path}, \cite{peng2025planner}, \cite{kim2025train}), and enabling resampling of tokens (\cite{von2025generalized}, \cite{wang2025remasking}, \cite{schiff2026learn}). DPLM's approach to this challenge is a specific decoding strategy that selectively remasks based on a combination of logit size (larger logits are less likely to be remasked) and Gumbel noise. However, typically these strategies are used to increase pLDDT or some other metric, rather than match the training distribution. 

\begin{figure}[h!]
    \centering
    \includegraphics[width=.75\textwidth]{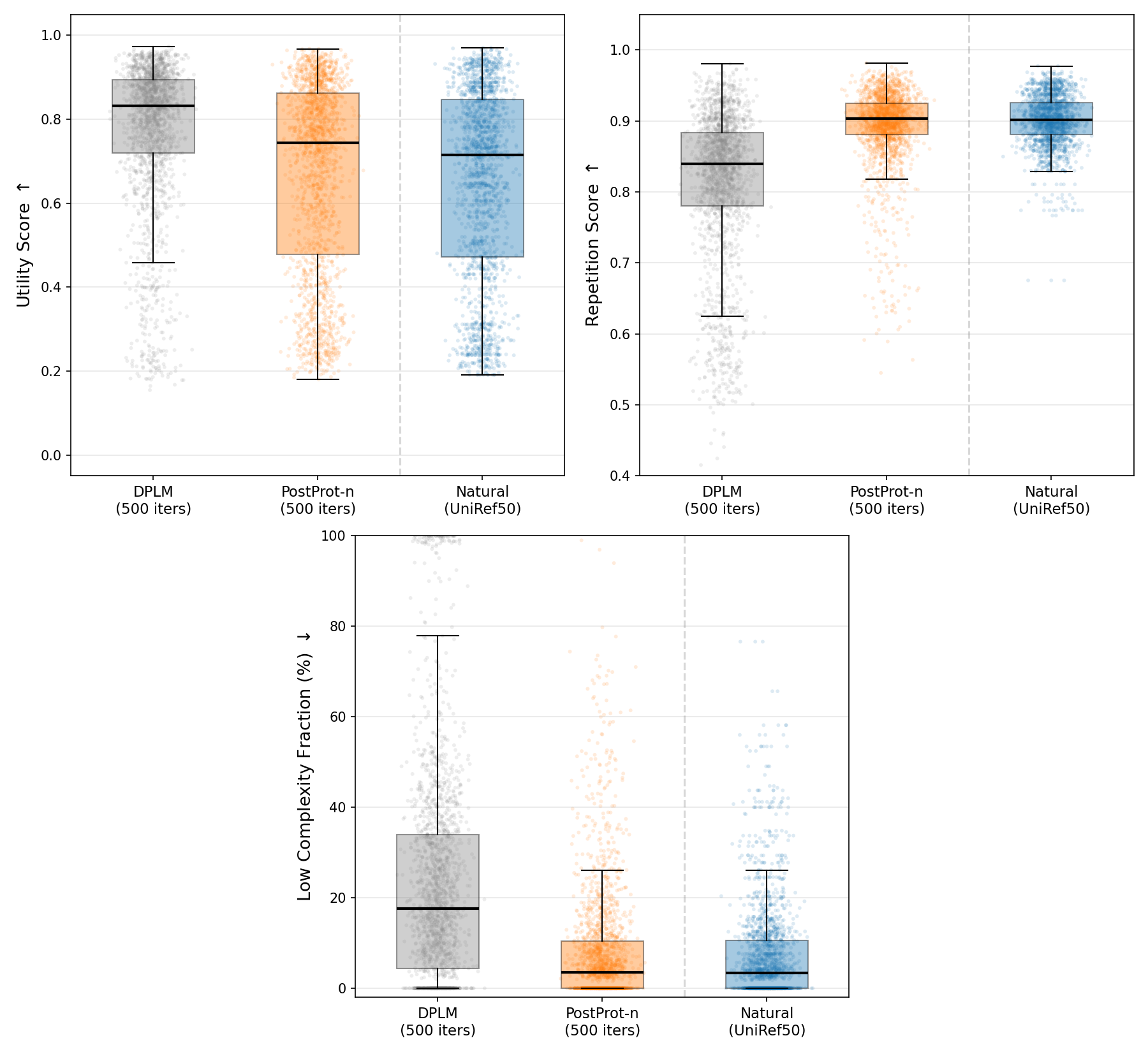}
    \caption{PostProt-n is better calibrated to the distribution of natural proteins on Utility and Low Complexity}
    \label{fig:PostProt-n}
\end{figure}

Intriguingly, when we ablate the RL post-training in our pipeline, we find that the self-correction fine-tuned model, paired with the original sampling procedure in DPLM is the most calibrated model on our metrics, Utility, Repetition, and Low Complexity. This demonstrates that self-correction fine-tuning can be a useful tool for calibrating generative protein language models. We term this self-corrected intermediate checkpoint PostProt-n. To further show we are matching the natural distribution, we adapt the sequence-based Fr\'echet Distance (FD) from DiMA (\cite{meshchaninov2024diffusion}), but embedding our generations with ESM2-650M (\cite{lin2023evolutionary}). 

\begin{table}[h]
\centering
\caption{Fr\'echet Distance (FD) in ESM-2 650M embedding space between
2000-sequence model generations and a 50{,}000-sequence UniRef50 validation
reference.}
\label{tab:fd_natural_seco_dplm}
\begin{tabular}{lcc}
\toprule
Model & $n_{\text{seqs}}$ & FD (ESM-2) $\downarrow$ \\
\midrule
Natural (UniRef50) & 2000 &  1.05 \\
PostProt-n                 & 2000 &  1.72 \\
DPLM                 & 2000 & 17.42 \\
\bottomrule
\end{tabular}
\end{table}

This leads to the question of why Self-Correction fine-tuning has improved over the original masked diffusion objective in sampling from the natural distribution. To understand this, we can consider the key insight from the self-correction literature that there is a mismatch between training and sampling in discrete diffusion. At training time, we mask tokens at random and train on the predictions for the masked tokens. Thus the model only ever sees clean context in training -- the unmasked tokens at time step $t$ are assumed to be correct. But at inference time, at time steps preceding $t$, the model may have sampled suboptimal tokens that are now treated as canonical context at step $t$. Even when the model is allowed to resample these tokens, they may be unlikely to change. 

\begin{table}[h]
\centering
\caption{Mean KL divergence between model pairs during denoising, split by whether the position is currently masked or already unmasked.}
\label{tab:kl_pairs}
\begin{tabular}{lccc}
\toprule
Pair & Step & Masked & Unmasked \\
\midrule
DPLM vs PostProt-n      & 125 & 0.051 & 0.188 \\
DPLM vs PostProt-n      & 250 & 0.080 & 0.214 \\
\midrule
DPLM vs PostProt      & 125 & 0.068 & 0.148 \\
DPLM vs PostProt      & 250 & 0.075 & 0.185 \\
\midrule
PostProt-n vs PostProt       & 125 & 0.035 & 0.025 \\
PostProt-n vs PostProt       & 250 & 0.010 & 0.007 \\
\bottomrule
\end{tabular}
\end{table}

\begin{table}[h]
\centering
\caption{Mean max logit during denoising, split by whether the position is currently masked or already unmasked. The differences between models is much larger for unmasked tokens.}
\label{tab:max_logit_models}
\begin{tabular}{lccc}
\toprule
Model & Step & Masked & Unmasked \\
\midrule
DPLM   & 125 & 3.20 & 7.35 \\
DPLM   & 250 & 4.12 & 8.51 \\
\midrule
PostProt-n    & 125 & 2.65 & 4.70 \\
PostProt-n    & 250 & 3.31 & 5.56 \\
\midrule
PostProt    & 125 & 3.04 & 5.42 \\
PostProt    & 250 & 3.61 & 6.07 \\
\bottomrule
\end{tabular}
\end{table}

We now show that self-correction fine-tuning surgically targets this training and sampling mismatch. For 200 sequences, we proceed partway through a sampling trajectory with DPLM, that is we complete 125 or 250 of the 500 iterations, and thus our sequences are 25\% or 50\% unmasked. For these sequences, we run a single forward pass with DPLM, with PostProt-n, and with PostProt to get the logits and probability distributions over the masked and unmasked amino acids. Intriguingly, the mean KL divergence over positions between DPLM and PostProt-n at masked positions is very small. But the mean KL divergence at unmasked positions is much larger, meaning PostProt-n is more able to replace amino acids already in context rather than treat them as ground-truth. Similarly, the logit sizes between DPLM and PostProt-n at masked positions are similar, but the logits for DPLM at unmasked positions are much larger. This makes them much less likely to get remasked during DPLM's inference. Thus, during a rollout, DPLM and PostProt-n will generate nearly identically at masked positions, but only PostProt-n will make substitutions to correct unnatural sampling (such as one or two amino acid repeats) mid-rollout. 

\begin{figure}[h!]
    \centering
    \begin{subfigure}{\linewidth}
        \centering
        \includegraphics[width=\linewidth]{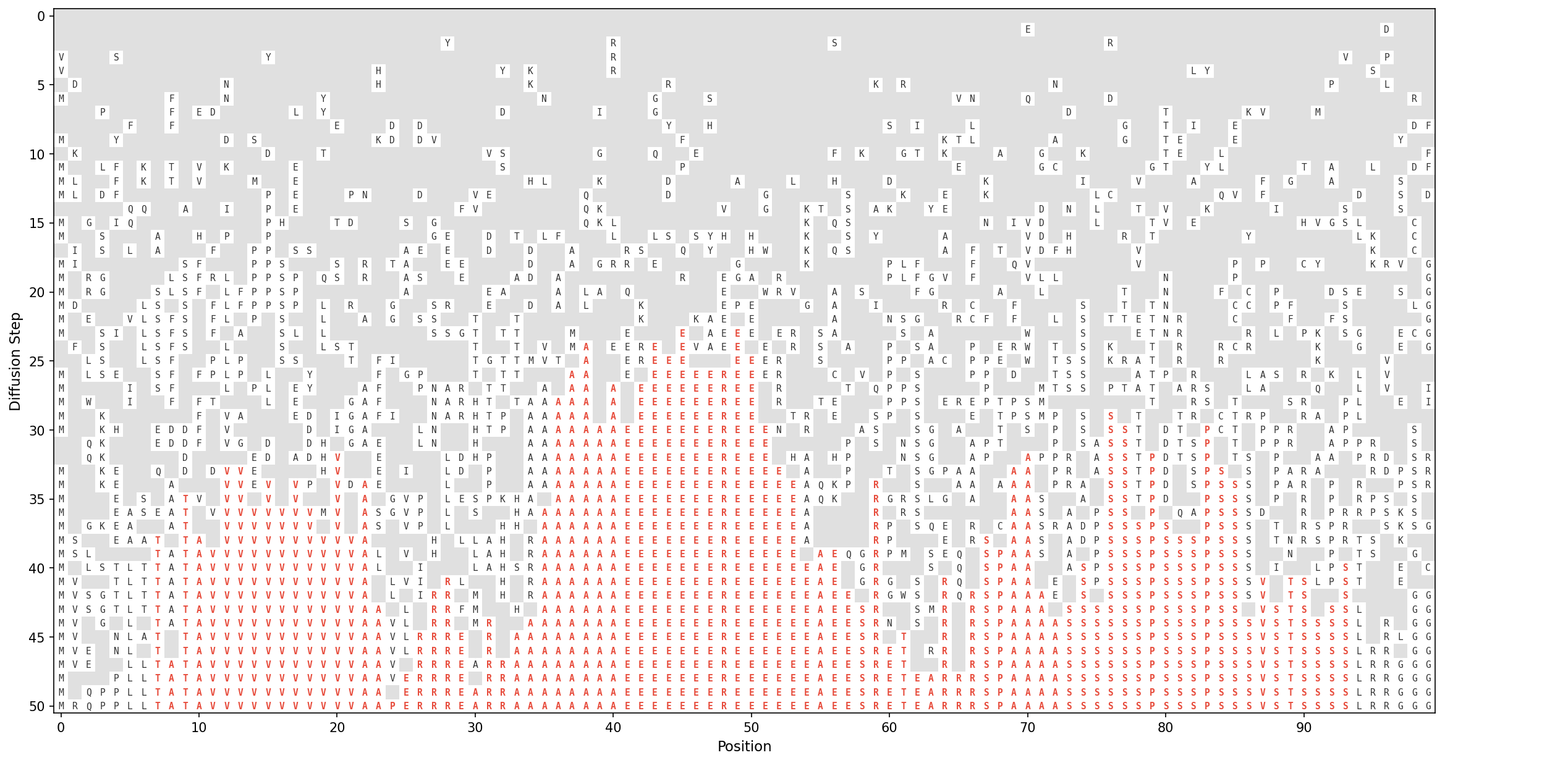}
    \end{subfigure}
    
    \vspace{0.5em}  
    
    \begin{subfigure}{\linewidth}
        \centering
        \includegraphics[width=\linewidth]{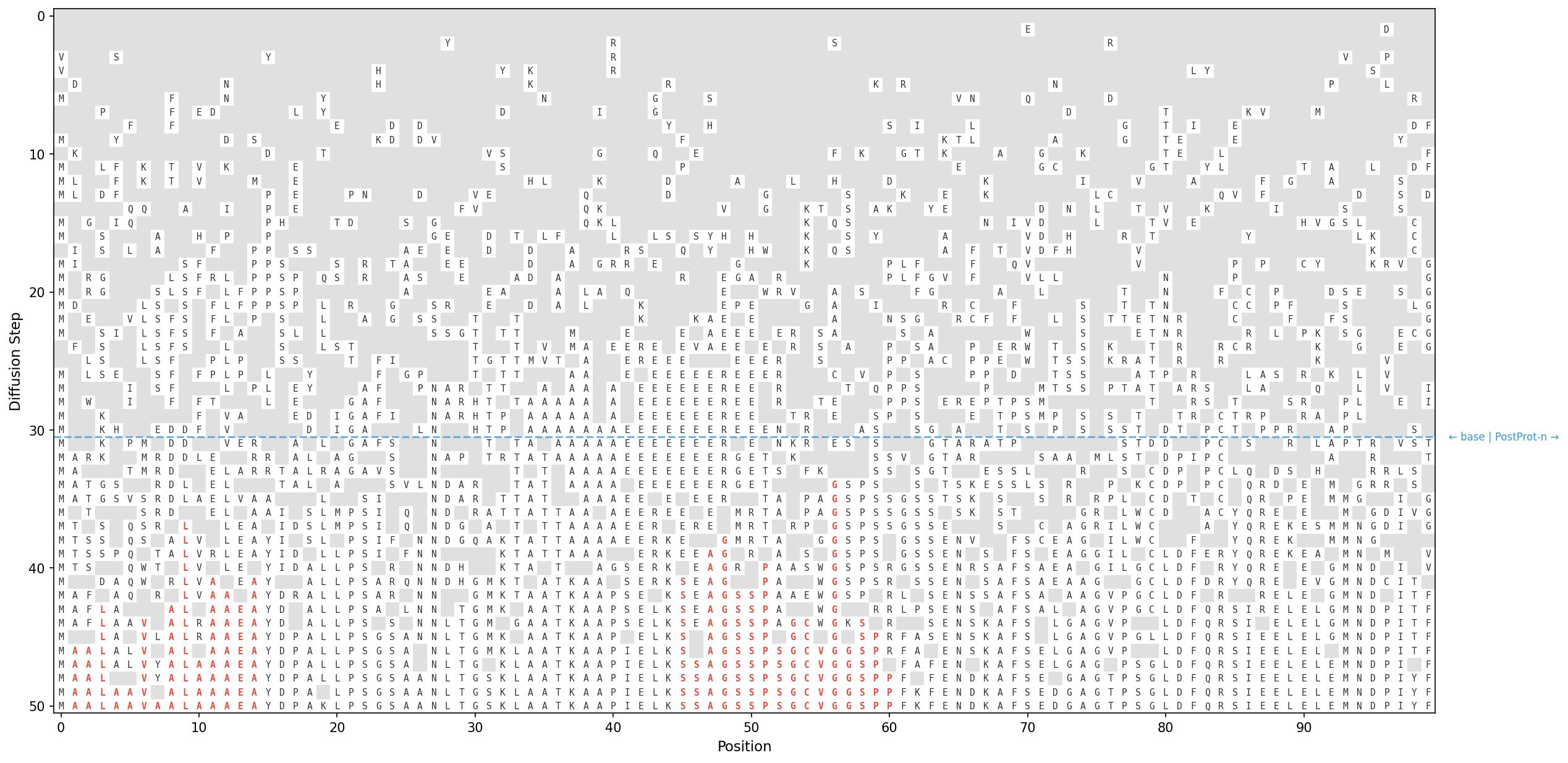}
        \label{fig:bottom}
    \end{subfigure}
    \caption{a) DPLM rollout that degenerates into repetition. Low Complexity regions are in red. b) Rollout that applies our PostProt-n checkpoint from step 31 onwards. We can see that repetitive regions are more likely to be remasked and replaced, avoiding the Low Complexity cascade in DPLM.}
    \label{fig:rollouts}
\end{figure}

To see this in practice, we can visualize one rollout with DPLM that will degenerate into repetition, and see PostProt-n on the same rollout path in Figure \ref{fig:rollouts}. For visual simplicity, we use 50 iterations for each model, with Low Complexity regions in \textcolor{red}{red} (if not remasked for the remainder of the rollout). For DPLM, we can see how small repetitive stretches cascade outward, for example with the SS repeat at position 78 in step 30 eventually becoming a repeat of length 6 by the end. For PostProt-n, we begin with the DPLM sequence at step 30 and generate until the the end using our model. We can clearly see the difference -- the repetitive stretch of Alanines (A) and Glutamate (E) in the DPLM rollout that were never remasked, are quickly remasked in the PostProt-n rollout and replaced. 

\section{A drop-in change in DISCO to use PostProt-n reduces E+K content}

As mentioned above, DISCO is a state-of-the-art generative model that produces self-consistent protein sequences and structures. The model can produce novel enzymes with demonstrated reactivity. However, one potential challenge is the model overgenerates E and K amino acids relative to the PDB. This is important because recent works have shown that excessive E and K content was a predictor of issues using those sequences in the wet lab (\cite{kosonocky2026validation},\cite{didi2026scaling}). Thus, there is an opportunity to correct this behavior while maintaining model performance. 

The DISCO architecture modifies AlphaFold 3 by replacing the MSA module with a frozen discrete diffusion protein language model, in this case DPLM, that is used in AlphaFold's Pairformer representation. They made this change to inject evolutionary information into the model, but wanted the flexibility to create this representation with an arbitrary number of masked amino acids. Importantly, DISCO does not directly sample from DPLM, just running one forward pass per unmasking step for these representations. DISCO has a separately trained discrete diffusion prediction head. It is plausible, though, that the behavior we saw in comparing DPLM and PostProt-n could be applicable within the diffusion step: namely, that if PostProt-n is more skeptical of E and K in the in-progress sequence and produces different representations at the unmasked positions, using this checkpoint may influence the distribution from the discrete diffusion head. Because the PostProt-n intermediate checkpoint was intentionally meant to broadly match natural proteins and evolutionary information, we experiment with this checkpoint rather than PostProt.

\begin{table}[h]
\centering
\caption{Glutamate+lysine (E+K) fraction in DISCO-generated sequences (seed-matched comparison).}
\label{tab:disco_ek}
\begin{tabular}{lccc}
\toprule
Setting & E+K \% (DPLM) & E+K \% (PostProt-n) & \% Improvement \\
\midrule
Conditional ($n=300$)   & 29.6 & \textbf{28.1} & 5.1 \\
Unconditional ($n=601$) & 35.4 & \textbf{32.9} & 7.1 \\
\bottomrule
\end{tabular}
\end{table}

\begin{table}[h]
\centering
\caption{Low-complexity (LC) fraction in DISCO-generated sequences .}
\label{tab:disco_lc}
\begin{tabular}{lccc}
\toprule
Setting & LC \% (DPLM) & LC \% (PostProt-n) & \% Improvement \\
\midrule
Conditional ($n=300$)   & 24.8 & \textbf{22.6} &  9.2 \\
Unconditional ($n=601$) & 37.8 & \textbf{30.0} & 20.6 \\
\bottomrule
\end{tabular}
\end{table}

\begin{table}[h]
\centering
\caption{Self-consistency of unconditional DISCO-generated sequences ($n=601$
each) showing that both checkpoints perform nearly identically}
\label{tab:disco_uncond_sc}
\begin{tabular}{lccccccc}
\toprule
 & \multicolumn{2}{c}{pLDDT $\uparrow$} & \multicolumn{2}{c}{scRMSD (\AA) $\downarrow$} & \multicolumn{2}{c}{scTM $\uparrow$} & scTM $\geq 0.5$ $\uparrow$ \\
\cmidrule(lr){2-3} \cmidrule(lr){4-5} \cmidrule(lr){6-7}
Model & Mean & Median & Mean & Median & Mean & Median & \\
\midrule
DPLM         & \textbf{87.46} & \textbf{89.30} & \textbf{1.67} & 0.97          & \textbf{0.93} & 0.97 & \textbf{96.7\%} \\
PostProt-n   & 87.30          & 89.03          & 1.88          & \textbf{0.94} & 0.92          & 0.97 & 96.2\% \\
\bottomrule
\end{tabular}
\end{table}

As shown in Table \ref{tab:disco_ek}, just switching DISCO to use our PostProt-n checkpoint instead of the original checkpoint reduces E+K sampling by 5.1\% in the conditional setting (conditioning on a ligand) and 7.1\% in the unconditional setting. This change involves no training of DISCO and no architectural changes to the model. 

Switching also reduces low complexity content, particularly in the unconditional setting. In this case, segmasker is flagging compositionally biased regions, not the repeats we saw in DPLM. Still, this shows that the PostProt-n checkpoint reduces the model's compositional biases. Switching does not seem to incur a real cost in structure quality or self-consistency, as shown in Table \ref{tab:disco_uncond_sc}.

\section{Conclusion}

In this work we introduce PostProt, a post-trained generative discrete diffusion protein language model that generates 25x faster than DPLM, and eliminates DPLM's highly repetitive failure mode, without hurting foldability. We show that our self-corrected model, PostProt-n, used to initialize PostProt, is the key to reducing repetition by altering the logits primarily at already unmasked positions. Finally, we show that this self-corrected checkpoint can be a training-free replacement for DPLM within DISCO to slightly improve the overgeneration of problematic amino acids. Here, we note several limitations, first we only attempted RL with REINFORCE, and other RL methods may further improve performance. Additionally, RL with different oracles, rather than strictly ESMFold, may help with overall Utility across oracles and foldability across model biases. Finally, we note that despite MARA (and other regularization methods) we noticed mode collapse when training for too long, thus pointing to room for improvement that would allow for longer RL training. Thus, frequent evaluation to determine an appropriate length of RL training was a key focus of exploration. 

We believe this work can be a beneficial demonstration that post-training biological models with a combination of supervised fine-tuning and RL can remove unwanted biases, pathological and undesirable behaviors, while maintaining or improving performance and efficiency.  

\newpage
\newpage
\newpage

\bibliographystyle{plainnat}   
\bibliography{references} 

\newpage

\appendix

\section{MARA algorithm}\label{sec:MARA}

For convenience, we provide MARA's Algorithm 1 from \cite{gx2025kl}. Our changes to the algorithm are in  \ref{sec:Methods}

\begin{algorithm}
\caption{Mode Anchored Reward Augmentation (MARA), within a sampled batch. \\ \textcolor{blue}{Changes from a standard RL algorithm are in blue.}}
\begin{algorithmic}[1]
\State \textbf{Given:} initial policy $\pi_\theta$, reference distribution $\pi_{\text{ref}}$, reward function $R$, regularization coefficient $\beta$, threshold of good answers $\tau \in \mathbb{R}$, $\tau \leq \max_y R(y)$, and trajectory batch $\{y_i\}_{i=1}^{N} \sim \pi_\theta$.
\State \textcolor{blue}{Pick anchor trajectory: $z = \arg\max_{y_i} \pi_{\text{ref}}(y_i)$, s.t. $R(y_i) \geq \tau$}
\For{each $y_i$ in batch}
    \If{$R(y_i) \geq \tau$}
        \State \textcolor{blue}{Augment: $\bar{r}_i = R(z) + \beta\bigl(\log \pi_{\text{ref}}(z) - \log \pi_{\text{ref}}(y_i)\bigr)$}
    \Else
        \State Keep same: $\bar{r}_i = R(y_i)$
    \EndIf
\EndFor
\State Optimize policy parameters $\theta$ using augmented rewards $\{\bar{r}_i\}_{i=1}^{N}$.
\end{algorithmic}
\end{algorithm}

\section{Hyperparameter details}

\subsection{DPLM}

For our self-correction phase, we trained on the UniRef50 train split for 15,625 steps in order to see 500K natural sequences, at batch size 8 with 4 gradient accumulations. We use a learning rate of $1\text{e-}5$. We filtered UniRef50 to only select sequences between 50 and 512 amino acids long. 

For our REINFORCE training, we train for 105 training steps at batch size 8 with 4 gradient accumulations, with LoRA \ fine-tuning of rank 16, and a learning rate of $5\text{e-}5$. Each batch consisted of rollouts of the same length, chosen uniformly at random between 64 and 256 amino acids. All rollouts were unconditional. For MARA we used $\beta$ of 0.05. 

When generating from our models, we first choose a random length distribution, uniformly at random between 50 and 512 amino acids, then use that same distribution across models. For the natural proteins comparison with UniRef50, we sample from UniRef50 with replacement to exactly match the length distribution of the generations. 

\subsection{ESM3}

For our self-correction phase, we trained on the UniRef50 train split for 15,625 steps in order to see 250K natural sequences, at batch size 2 with 8 gradient accumulations. We use a learning rate of $1\text{e-}4$. We filtered UniRef50 to only select sequences between 50 and 512 amino acids long. 

For our REINFORCE training, we use the same procedure as for DPLM. 

\section{Metrics details}

We adopt the Repetition and Utility scores from UCCS \cite{zhang2026controlling}. The repetition score consists of three components, token entropy, distinct 2-grams and 3-grams, and a homopolymer score. For convenience, all formulas are repeated here. The token entropy formula is:

\begin{align*}
H_{\mathrm{norm}}(x) = \frac{-\sum_{a \in \mathcal{A}} p(a) \log_2 p(a)}{\log_2 |\mathcal{A}|}, \quad H_{\mathrm{norm}}(x) \in [0, 1]
\end{align*}

The n-gram formula is: 

\begin{align*}
\text{Distinct-}n(x) = \frac{|\text{unique ngrams}_n(x)|}{|\text{ngrams}_n(x)|}.
\end{align*}

The homopolymer score formula is: 

\begin{align*}
R_{\mathrm{hpoly}}(x) = 1 - \frac{1}{T} \sum_i \ell_i \cdot \mathbf{1}(\ell_i \geq k),
\end{align*}

And the four metrics are aggregated accordingly:

\begin{align*}
R(x) = \tfrac{1}{3}\left( H_{\mathrm{norm}}(x) + \tfrac{1}{2}\big(\text{Distinct-2}(x) + \text{Distinct-3}(x)\big) + R_{\mathrm{hpoly}}(x) \right).
\end{align*}

The Utility score is an average of the ESMFold pLDDT and pTM confidence scores. 

\begin{align*}
U(x) = \tfrac{1}{2}\big( \text{pLDDT}(x) / 100 + \text{pTM}(x) \big),
\end{align*}

\section{Impact Statement}

This model is meant to help generate novel proteins. As a result, it has the potential to be used for therapeutics and other important beneficial applications. That said, there is the concern that malicious actors would use the model to generate proteins that could be used for harm. Given that this work is in the vein of existing generative protein language models, we believe the benefits outweigh the risks of releasing these models. 

\section{Usage of Large Language Models}

LLMs were used carefully to support the authors in implementing methods, running experiments, formatting graphs, and formatting tex code. 


\newpage

\end{document}